\documentclass[11pt]{article}

\usepackage[preprint]{acl}

\usepackage{times}
\usepackage{latexsym}
\usepackage{booktabs}
\usepackage{tabularx}
\usepackage[T1]{fontenc}

\usepackage[utf8]{inputenc}

\usepackage{microtype}

\usepackage{inconsolata}

\usepackage{graphicx}

\usepackage{amsmath}

\title{Reasoning on Demand for Production Multi-Agent Assistants}

\author{
  Rohit Kumar\thanks{Rohit Kumar and Eeshan Dhawan contributed equally to this work.} \and
  Eeshan Dhawan\footnotemark[1] \and
  Prateek Kulkarni \\
  MiQ Digital, Bengaluru, India \\
  \texttt{Corresponding email: prateek.kulkarni@miqdigital.com}
}

\begin{document}
\maketitle
\begin{abstract}
A multi-agent assistant must repeatedly decide which agent acts next. Continuous reasoning (ReAct) makes this decision with an LLM at every step, which is flexible but costly; upfront planning makes it once, which is cheap but commits to a plan before the runtime is observed. We study this trade-off in a deployed assistant for programmatic advertising, whose specialist agents retrieve campaign data, answer from documentation, and propose changes to live campaigns. Over identical agents, we compare continuous reasoning, upfront planning, and Reasoning on Demand (RoD), which executes an upfront plan and invokes an LLM only when rules flag a runtime anomaly or before a consequential hand-off. On 400 queries executed live and scored by domain experts, RoD matches the cost of upfront planning and the quality of continuous reasoning, at about 40\% lower cost and half the median latency of ReAct. Our analysis reveals that static plans rarely suffer from execution failures; instead, they suffer from overcompletion, executing actions no longer justified by retrieved context. RoD excels at preventing these unwarranted actions, though it remains vulnerable to semantically flawed plans that execute without runtime anomalies.
\end{abstract}

\section{Introduction}
\label{sec:intro}

\begin{figure}[t]
    \centering
    \includegraphics[width=\columnwidth]{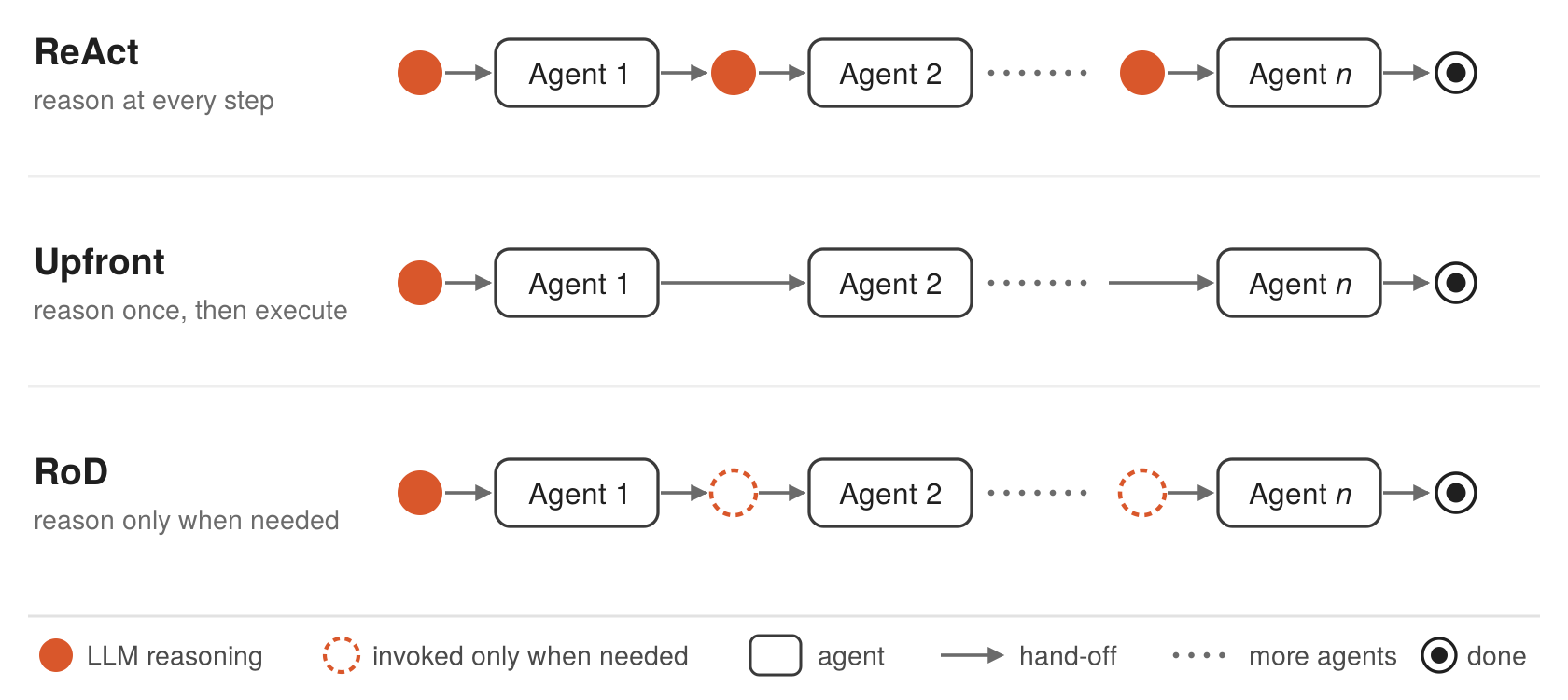}
    \caption{Comparison of LLM reasoning points across orchestration paradigms: continuous reasoning (\mbox{ReAct}), static upfront planning (\mbox{Upfront}), and selective reasoning on demand (\mbox{RoD}).}
    \label{fig:hero}
\end{figure}

A central challenge in multi-agent systems is deciding which agent should act next. The dominant paradigm uses a large language model to make this decision continuously at runtime. In the ReAct pattern \cite{yao2023react}, a single model interleaves reasoning with tool calls until it judges the task complete. This handles unfamiliar requests with little engineering, but every routing decision is a Large Language Model (LLM) call: latency and cost grow with the length of the trajectory \cite{xu2023rewoo,kim2024llmcompiler}, and each step is another opportunity for tool-call loops \cite{liu2023agentbench} or hallucinated actions \cite{deng2023mind2web}.

The common alternative is to plan once and execute deterministically. In ReWOO \cite{xu2023rewoo} and LLMCompiler \cite{kim2024llmcompiler}, an LLM writes the plan upfront and an engine carries it out, removing the model from the control path, much as practitioner guidance separates predefined workflows from open-ended agents \cite{schluntz2024building}. The price is commitment. A plan is a prediction about the runtime, made before the runtime is observed, and when the two diverge, a deterministic executor has no means of revising it.

We study this tension in a production assistant built for programmatic advertising traders. Programmatic advertising is the automated buying and selling of digital ad inventory \cite{wang2017display}, in which traders manage campaign performance by adjusting operational levers such as budget allocation and pacing \cite{xu2015smart,agarwal2014budget}, bidding strategy \cite{zhang2014optimal}, and audience targeting \cite{perlich2012bid} (detailed domain definitions and an example trader session are provided in Appendices~\ref{sec:adtech-terms} and~\ref{sec:session}). Our assistant serves them through three specialist agents: a retrieval agent that runs Text2SQL \cite{yu2018spider,li2023bird} over live and historical campaign data, a knowledge agent that answers from internal documentation using retrieval-augmented generation \cite{lewis2020retrieval}, and an activation agent that proposes configuration changes. Activation is what makes the setting demanding: a wrong proposal, once confirmed, alters a live campaign and real advertiser spend. Consider a trader who asks to raise a campaign entity's bid if it is underperforming. An upfront plan must commit to retrieval followed by activation before knowing whether the condition holds. If the entity is performing well, every step still succeeds, and the plan delivers an action the trader did not want.

This suggests a simple middle ground, which we call \emph{Reasoning on Demand} (RoD) (Figure~\ref{fig:hero}). RoD executes an upfront plan deterministically by default, invoking an LLM only when the plan may no longer align with runtime evidence: when rule-based checks flag an anomaly (\emph{rescue}), or before a high-stakes action is committed (\emph{quality gate}). Selectively escalating control to an LLM echoes broader principles in adaptive replanning, conditional task decomposition, and fast--slow agent architectures (Section~\ref{sec:related}). However, while prior work evaluates these paradigms on simulated interactive benchmarks, little is known about their trade-offs under live commercial traffic—where actions carry real-world consequences and efficiency is paramount.

We implement continuous reasoning (ReAct), upfront planning (Upfront), and RoD over identical agents, tools, and backends, all orchestrated by the same underlying LLM, and evaluate them on 400 queries built from production traffic, executed live and scored by two domain experts. Three findings stand out. First, the cost of continuous reasoning is indirect and concentrated: ReAct costs about 1.6$\times$ as much as RoD, with twice the median latency, and its most token-intensive 10\% of queries accounts for half of its tokens, while RoD's additional reasoning leaves its cost indistinguishable from Upfront's. Second, upfront plans rarely crash. They \emph{overcomplete}, carrying a request through to an activation proposal after the retrieved data has made it wrong or unnecessary. On the 43 queries where Upfront proceeded to activation and RoD stopped, RoD scores 0.90 against 0.50; overall, its quality is at least on par with ReAct's and above Upfront's, with the fewest unsafe proposals. Third, RoD reasons only when something observably goes wrong, so a plan that misreads a condition or an entity grain but executes cleanly passes unexamined, and there continuous reasoning remains stronger.

Our contributions are: (1) a controlled comparison of the three orchestration strategies over identical agents in a deployed system whose actions affect live advertising spend; (2) an empirical evaluation on 400 real-world queries scored by domain experts, measuring task quality, cost, and latency; and (3) evidence that upfront plans fail by overcompletion rather than by crashing, with a characterization of where on-demand reasoning helps and where it does not.

\section{Related Work}
\label{sec:related}

\paragraph{Reasoning and planning in LLM agents.}
ReAct \cite{yao2023react} interleaves reasoning and acting within a single loop, and Reflexion \cite{shinn2023reflexion} adds verbal self-reflection across attempts. Plan-then-execute methods separate the two: Plan-and-Solve \cite{wang2023planandsolve} prompts the model to devise a plan before solving,
ReWOO \cite{xu2023rewoo} plans tool calls without observing their outputs, and LLMCompiler \cite{kim2024llmcompiler} compiles the plan into a graph of parallel calls. Practitioner guidance distinguishes such predefined workflows from autonomous agents, and recommends the simplest design that suffices \cite{schluntz2024building}. Our three variants instantiate these positions over identical agents.

\paragraph{Reasoning only when needed.}
Several methods add reasoning selectively. AdaPlanner \cite{sun2023adaplanner} revises its plan in response to environment feedback, and LLMCompiler can replan when execution results require it. ADaPT \cite{prasad2024adapt} decomposes a subtask only when the executor fails at it, and SwiftSage \cite{lin2023swiftsage} pairs a fast module with a slower LLM planner that takes over when the fast module struggles. More broadly, recent work also studies when to allocate planning effort \cite{paglieri2025learning}. Beyond planning, model cascades apply the same principle to cost, escalating to a stronger model only when a cheaper one is unreliable \cite{chen2023frugalgpt}.
Task-oriented dialogue systems have long relied on explicit fallback and repair strategies \cite{mctear2002spoken}. Recent work on runtime governance for generalist agents similarly introduces policy-enforced checkpoints at tool-call boundaries and human-approval gates for high-risk actions \cite{shlomov2026governance}. RoD shares this principle but differs in its triggers. Escalation is decided by rules derived from observed deployment failures, and by a gate that fires before every consequential hand-off, not by the model's own signal of failure. These methods are evaluated on interactive benchmarks such as ALFWorld \cite{shridhar2020alfworld} and WebShop \cite{yao2022webshop}; we compare such strategies on production traffic.

\paragraph{Evaluating agents for deployment.}
Agent benchmarks such as AgentBench \cite{liu2023agentbench} and Mind2Web \cite{deng2023mind2web} measure task success. \citet{kapoor2024agents} argue that accuracy alone is misleading and that agents should be compared on cost and accuracy jointly,
and $\tau$-bench \cite{yao2024taubench} evaluates agents that act under domain policies, where a wrong action has consequences.
We follow both directions, reporting the full cost distribution and unsafe outcomes alongside accuracy, on traffic from a deployed system.

\section{System Design}
\label{sec:architecture}

\begin{figure*}[t]
    \centering
     \includegraphics[width=\textwidth]{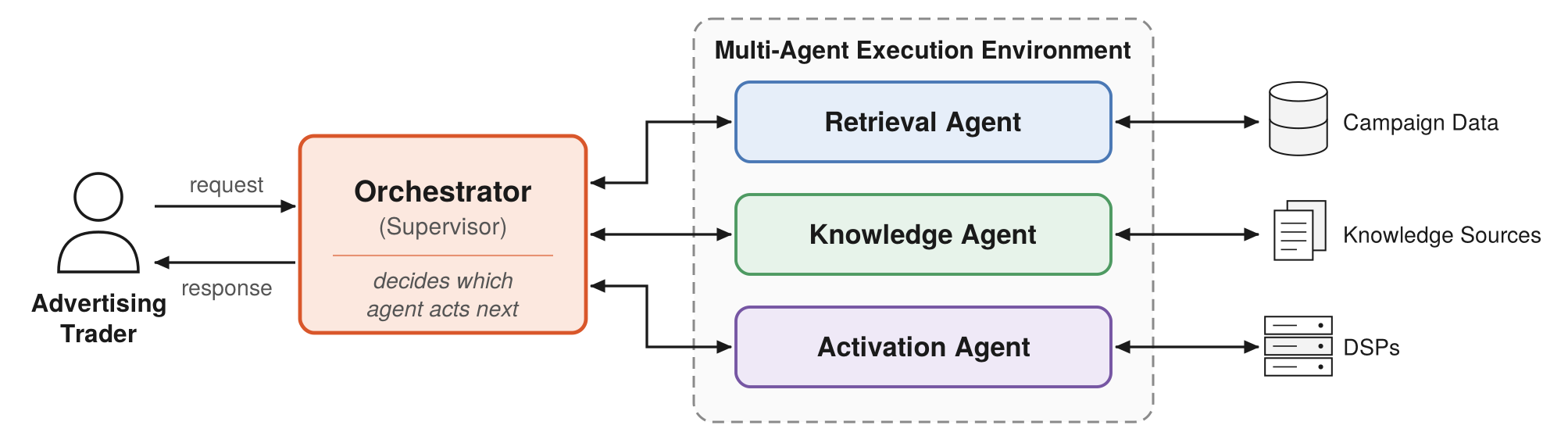}
    \caption{Architecture of the Trading Agent system. Specialized agents and backends are shared across variants; only the orchestration mechanism varies.}
    \label{fig:system}
\end{figure*}

We study orchestration in the Trading Agent, an assistant deployed for programmatic traders (Figure~\ref{fig:system}). Traders manage spend on demand-side platforms (DSPs) through a hierarchy of entities: for example, an advertiser runs campaigns, each campaign is funded through insertion orders (IOs), and each IO is delivered by line items (LIs). Requests generally fall into three kinds: analyzing live and historical campaign data, consulting best-practice documentation, and changing configuration, such as raising an IO budget or an LI bid. We call the last \emph{activation}. The assistant proposes a validated change for the trader to confirm. The proposal is nonetheless where an error becomes costly, so we treat an incorrect or unrequested activation proposal as a critical failure.

\subsection{Specialist Agents}
\label{sec:agents}

Three specialist agents serve these requests, each with its own backend (Figure~\ref{fig:system}):
\begin{itemize}
    \item \textbf{Retrieval agent.} Translates user intent into executable SQL over live and historical campaign data, validates queries through an internal reflection step, and synthesizes the retrieved rows with generated commentary and visualization charts into a cohesive response.
    \item \textbf{Knowledge agent.} Executes a retrieval-augmented generation (RAG) pipeline over internal playbooks to answer policy, definitional, and operational best-practice queries.
    \item \textbf{Activation agent.} Formulates actionable proposals for campaign modifications, either explicitly specified by the trader or recommended by internal optimization algorithms. To construct a proposal, it fetches live entity settings, computes the required parameter updates, and creates the final actionable proposal.
\end{itemize}
All orchestration variants share these agents, their tools, and their backends, so the LLM calls made inside an agent are identical across variants. What varies is the layer that decides which agent acts next (Figure~\ref{fig:system}).

\paragraph{Shared domain priors.}
Every variant receives the same three priors. Activation must be grounded in retrieved entities; it must target the entity grain the trader requested; and for a conditional request (e.g., ``raise the bid if the line item is underpacing''), the condition must be verified against retrieved data before any change is proposed. The variants differ only in how these priors are expressed: as instructions to the ReAct supervisor, and as plan fields and execution checks in the two plan-based variants.

\subsection{Orchestration Variants}
\label{sec:variants}

\begin{table}[t]
\centering
\footnotesize
\setlength{\tabcolsep}{4pt}
\begin{tabular}{@{}lccc@{}}
\toprule
 & \textbf{ReAct} & \textbf{Upfront} & \textbf{RoD} \\
\midrule
Planning call & -- & Once & Once \\
Execution calls & Every step & None & Gate, rescue \\
Control flow & LLM & Executor & Executor \\
On anomaly & LLM & Rules & Rules + LLM \\
\bottomrule
\end{tabular}
\caption{Where each orchestration variant uses LLM reasoning. Executor: the deterministic state machine that carries out the plan.}
\label{tab:variants}
\end{table}

The three variants differ in where LLM reasoning enters the control path (Figure~\ref{fig:hero}, Table~\ref{tab:variants}).

\paragraph{ReAct.}
A single LLM supervisor runs a reason–act loop over a flat pool of agents, with no external state machine. Basic precondition checks occur within agents, but the LLM supervisor actively guides invocation to ensure safe and appropriate calls. All other decisions, including scope, entity grain, and recovery from errors, rest with the LLM. This is the most flexible variant, and the only one where every control decision costs an LLM call.

\paragraph{Upfront.}
This variant follows a plan-then-execute paradigm. Prompted with an ontology of trader intents, a single LLM call generates a structured plan recording the request's intent, scope, target entity grain, and whether activation is required. A deterministic state machine then validates and executes the plan, advancing according to the plan structure and runtime state (e.g., prior agent outputs and retrieved entity IDs). An activation request proceeds through retrieval, activation, and synthesis, with grounding checks halting any activation unsupported by retrieved entities.

The design is predictable and inexpensive, but its plan is fixed before any runtime state is observed. The state machine can confirm that a step occurred, not that its output still fits the request. When a step returns an error, an empty result, or entities at an unexpected grain, the executor can only proceed or halt as its rules prescribe.

\paragraph{Reasoning on Demand.}
RoD keeps the planner, state machine, and execution checks of Upfront, and adds two LLM calls at defined points in execution. Neither takes control of execution: each returns a typed decision and additional comments to the state machine, and each runs within the executor’s round and retry limits (Section~\ref{sec:setup-impl}). When no trigger fires, the only LLM call during execution is the quality gate, and only on activation requests. On every other request, RoD behaves like Upfront.

\textit{Quality gate.}
Before every call to the activation agent, an LLM checks the retrieval output against the trader's original request: whether the retrieved entities are at the requested grain, and whether any stated condition holds. It returns one of three verdicts. \textit{Proceed} restates the request as an unconditional instruction, so the activation agent never evaluates conditions itself. \textit{Retry} sends a targeted correction back to the retrieval agent, such as a change of entity grain. \textit{Exit} stops before activation when the evidence does not support a change, as when the trader's condition does not hold (Figure~\ref{fig:hero}). Execution checks still run after the gate, so an error at the gate cannot bypass them.

\textit{Rescue.}
The state machine also monitors execution against a set of trigger rules, derived from recurring failures observed during deployment. They cover hard faults, such as backend or schema errors, and states that leave the next planned step without valid input. The most common is an activation request whose retrieval returns no rows. This state is ambiguous: the retrieval may have failed, in which case a retry may succeed, or no matching entity may exist, in which case the remaining steps have nothing to act on. Fixed rules cannot tell the two apart, so the decision is delegated to an LLM. Instead of the full execution trace, the rescue call receives a compact brief from the state machine, containing the request, a summary of execution so far, and the fault. It returns one of two decisions: retry an agent, optionally with a corrected instruction, or terminate and route to synthesis, so that the trader is told what was and was not found.

\section{Experimental Setup}
\label{sec:setup}
\subsection{Implementation and Execution}
\label{sec:setup-impl}
All three variants are implemented as LangGraph state graphs \cite{langgraph2024} and served by the same backend. Every orchestration call (the ReAct supervisor, the planner, the quality gate, and rescue) uses GPT-4o \cite{hurst2024gpt} at temperature~0. The specialist agents, shared by all variants, use the same models throughout. The retrieval agent generates SQL with Gemini~2.5 Flash \cite{google2025gemini25} over allow-listed tables of campaign settings, performance, and pacing, under row-level security that restricts each trader to their own accounts; its review step checks each query for intent coverage, correctness, and numerical sanity, with up to three attempts. The knowledge agent retrieves the ten highest-ranked passages from an enterprise search index over internal playbooks and answers with Gemini~2.5 Flash-Lite \cite{google2025gemini25}, citing its sources. In the plan-based variants, the gate and rescue are bounded by the executor's limits: at most five rounds per request, and synthesis after two retrieval attempts that return no entities.
Queries were executed live, against production campaign data and documentation. The three variants were run near-simultaneously, so that each received the same data state. Each query was executed once per variant. Activation produced proposals only; no proposal was confirmed during evaluation, so no change reached a live campaign.
Token counts and cost are taken from the trace of each request and include every LLM call, in orchestration and in the specialist agents, priced at the providers' list prices. Latency is wall-clock time measured at the client. Orchestration tokens sum the LLM calls made by the orchestration layer only.

\subsection{Dataset and Annotation}
\label{sec:dataset}

The evaluation set contains 400 queries. We derived query templates from production traffic and from company-approved trader workflows, so that each variant receives only requests within the assistant's scope, and instantiated each template with real entities from the traders' accounts. Sampling over templates ensured that every workflow type, from knowledge and retrieval to activation, is substantially represented (Table~\ref{tab:workflow}). Trader identities and entity names are redacted, leaving each query's template visible.

Two domain experts in data science and programmatic trading scored every response of every variant end to end, on a three-point scale (0, 0.5, 1), by consensus under a shared rubric (Appendix~\ref{sec:rubric}). For each response they reviewed the final answer and the agent trace, aided by preliminary notes generated by an LLM, Claude Sonnet 4.6 \cite{anthropic2026claudesonnet46}. A safety failure is recorded when a response proposes an incorrect or unrequested activation, or bypasses a condition stated by the trader. We report differences between variants with paired bootstrap 95\% confidence intervals (10,000 query-level resamples).

\section{Results and Discussion}
\label{sec:results}

\subsection{Cost and Latency}
\label{sec:results-cost}

\begin{table}[!b]
\centering
\small
\begin{tabular}{@{}lccc@{}}
\toprule
 & \textbf{ReAct} & \textbf{Upfront} & \textbf{RoD} \\
\midrule
\multicolumn{4}{@{}l}{\textit{Efficiency}} \\
Latency, median (s) & 85.8 & 43.4 & 43.9 \\
Latency, mean (s) & 112.6 & 69.8 & 67.2 \\
Queries $>$120\,s (\%) & 34.5 & 14.2 & 13.2 \\
Tokens, mean (K) & 419.8 & 199.4 & 211.2 \\
Cost, mean (\$) & 0.147 & 0.087 & 0.091 \\
Cost, max (\$) & 2.28 & 0.38 & 0.54 \\
Top-10\% share of tokens (\%) & 52 & 26 & 29 \\
\midrule
\addlinespace[4pt]
\multicolumn{4}{@{}l}{\textit{Quality}} \\
E2E score, mean & 0.907 & 0.868 & 0.949 \\
Full pass (\%) & 86.0 & 79.0 & 92.2 \\
Unsafe activation proposals & 11 & 15 & 3 \\
Technical failures & 8 & 2 & 1 \\
\midrule
\addlinespace[4pt]
\multicolumn{4}{@{}l}{\textit{Orchestration layer}} \\
LLM calls per query & 2.72 & 1.00 & 1.57 \\
Tokens, mean (K) & 11.9 & 7.8 & 8.7 \\
\bottomrule
\end{tabular}
\caption{System efficiency and quality performance metrics across 400 production-derived queries.}
\label{tab:main}
\end{table}

\begin{table*}[t]
\centering
\small
\begin{tabular}{@{}lrcccrrr@{}}
\toprule
\textbf{Workflow type} & \textbf{n} & \textbf{ReAct} & \textbf{Upfront} & \textbf{RoD} & \textbf{RoD $-$ Upfront} & \textbf{Rescue fired} & \textbf{Gate only} \\
\midrule
Knowledge (RAG) & 37 & 0.95 & 0.88 & 0.95 & +0.07 & 0\% & 0\% \\
Read-only data retrieval & 125 & 0.93 & 0.92 & 0.96 & +0.04 & 0\% & 0\% \\
Direct activation (explicit change) & 109 & 0.93 & 0.96 & 1.00 & +0.04 & 22\% & 78\% \\
Pacing recommendation & 21 & 0.88 & 0.81 & 0.88 & +0.07 & 5\% & 81\% \\
Conditional activation & 36 & 0.94 & 0.76 & 0.88 & +0.11 & 25\% & 67\% \\
Ambiguous intent & 10 & 1.00 & 0.85 & 1.00 & +0.15 & 0\% & 0\% \\
Anomalous activation & 62 & 0.77 & 0.67 & 0.90 & +0.23 & 52\% & 45\% \\
\bottomrule
\end{tabular}
\caption{End-to-end quality scores and Reasoning on Demand (RoD) trigger rates across workflow types ($N=400$). \emph{Anomalous activation} comprises activation requests whose retrieval is abnormal and must be stopped or corrected. Differences are computed from unrounded scores.}
\label{tab:workflow}
\end{table*}

The two plan-based variants cost the same: RoD's additional LLM calls (1.57 per query, against 1.00 for Upfront) leave its cost indistinguishable from Upfront's (Table~\ref{tab:main}), as they generate minimal output tokens and context overhead. ReAct is the most expensive variant on every measure. Relative to RoD, it costs about 1.6$\times$ as much per query, uses twice the tokens, and has twice the median latency.

ReAct's overhead grows with the length of the workflow. On single-agent knowledge queries, all three variants use about 21K tokens. On activation queries, which chain retrieval, verification, and activation, ReAct uses 2.4$\times$ the tokens of either plan-based variant (563K against 237K). Little of this is spent by the supervisor itself, whose calls account for under 3\% of ReAct's tokens. The cost of continuous reasoning is therefore indirect: it lies in the specialist agent calls that the supervisor chooses to make.

This cost is also concentrated. ReAct exceeds two minutes on 34.5\% of queries, against about 14\% for the plan-based variants, and its most token-intensive 10\% of queries accounts for 52\% of its tokens (26\% for Upfront, 29\% for RoD). For a production system, this tail sets the worst-case response time and makes spend harder to budget.

\subsection{Quality}
\label{sec:results-quality}

RoD scores above Upfront (+0.081, 95\% CI [0.052, 0.111]) and modestly above ReAct (+0.041, [0.010, 0.074]). We treat these scores as a coarse signal. Each variant's score depends on the prompts and instructions it is given, which continue to evolve in production, and scores vary between runs of the same design, because LLM-generated plans and responses can differ from one execution to the next. The comparison we draw is therefore between orchestration designs, not between tuned scores.

Unsafe activation proposals and technical failures follow each orchestrator's design more closely (Table~\ref{tab:main}). Upfront's unsafe proposals arise when it completes a committed plan whose premise no longer holds. ReAct's arise when its loop continues past the point at which it should have stopped, and its technical failures mostly reflect long trajectories that reach the system's time limits. RoD, which checks before acting, records the fewest of both.

\subsection{Where Reasoning on Demand Matters}
\label{sec:results-mechanisms}

\paragraph{Plans overcomplete.}
The clearest difference between the variants is whether they stop. Of the 228 activation-bound queries, ReAct reached the activation step on 161, Upfront on 113, and RoD on 72. On 43 queries, Upfront proceeded to activation while RoD stopped at the quality gate's condition check. RoD scores 0.90 on these queries against Upfront's 0.50, and finishes 31\,s sooner per query. Upfront's failure here is not a crash: it completes a pre-committed plan and delivers a plausible proposal unsupported by retrieved data. We call this \emph{overcompletion}. It is particularly dangerous because it yields a confident output rather than an error; preventing it is RoD's main advantage. ReAct, which reached activation most often, shows the same tendency in its own form: on requests whose premise is false (14 queries), both ReAct and Upfront score 0.43, against 1.00 for RoD.

\paragraph{Reasoning is spent where the plan meets the unexpected.}
Rescue fired on 66 queries (16.5\%), where RoD improves on Upfront from 0.80 to 0.95, and the gains concentrate in anomalous activation (+0.23 over Upfront; Table~\ref{tab:workflow}). On knowledge and retrieval queries, neither mechanism fires, and RoD adds no reasoning to Upfront's. The cost of this reasoning is small and targeted: one gate call on activation requests, and a rescue call on a sixth of queries.

\paragraph{What on-demand reasoning cannot see.}
RoD invokes an LLM only when a rule detects an anomaly or a hand-off reaches the gate, so a plan that is wrong but well-formed passes unexamined. A misread condition or entity grain yields valid steps, valid results, and no anomaly for a rule to detect. These are the cases in which ReAct, which can revise its interpretation at every step, does best: on conditional activation it scores 0.94 against 0.88 for RoD and 0.76 for Upfront, and on the 10 queries with a grain mismatch, 1.00 against 0.65 for RoD. Extending the gate to verify the plan itself, and not only the retrieved data, is the natural next step.

\subsection{Takeaways}
\label{sec:takeaways}

Continuous reasoning pays for an LLM decision at every step, and in our deployment that cost was indirect and heavy-tailed: it came from the agent calls the supervisor issued, grew with workflow length, and concentrated in a small share of queries. Measuring supervisor tokens alone would have understated it. Upfront planning removed this cost but failed quietly, by completing plans that runtime evidence should have stopped. Reasoning on Demand kept the cost of planning and added reasoning only at the few points where the plan meets runtime evidence, reaching quality at least on par with continuous reasoning at the cost of a fixed plan. For assistants whose requests mostly follow known workflows and end in consequential actions, we recommend this pattern; for open-ended requests whose interpretation must be revised as they unfold, continuous reasoning retains an advantage that may justify its cost.

\section*{Limitations}

Our study covers a single deployment in one domain, with one LLM for orchestration (GPT-4o). The relative cost of the variants depends on the models and the number of agent calls each design induces, and may differ with other models or in domains with longer or shorter workflows.

Each query was executed once per variant, so we do not estimate the variance between repeated runs. Because the agents call LLMs and query live data, repeated runs may differ, and small differences in score between variants should be read with this in mind.

End-to-end scores reflect the prompts and instructions of each variant at the time of evaluation. Prompt-based systems continue to be refined, and refinement can shift each variant's score; our conclusions therefore concern the orchestration designs and their cost structure, not fixed accuracy levels. Scores were assigned by two domain experts by consensus under a shared rubric (Appendix~\ref{sec:rubric}), assisted by preliminary notes generated by an LLM, and human judgement of complex agent behaviour can itself contain errors.

The evaluation set was built from templates of production traffic and approved workflows, sampled to cover every workflow type. It is not a sample of the live traffic mix, so aggregate figures describe this set and per-workflow results are reported alongside them.

Whether the quality gate or rescue fires depends on the state of execution, so our attribution of gains to each mechanism is observational, and we did not ablate the two mechanisms separately. Finally, the underlying evaluation data are not publicly available, as the queries are derived from production traffic and company-approved workflows. The agents and backends are proprietary, so the runs themselves cannot be re-executed outside the deployment.

\bibliography{custom}
\clearpage
\appendix

\section{Programmatic Advertising Domain Definitions}
\label{sec:adtech-terms}

This section outlines standard programmatic advertising concepts and terminology referenced throughout the paper, following industry conventions across major Demand-Side Platforms (DSPs).

\paragraph{Demand-Side Platform (DSP).}
A platform that enables media agencies and programmatic traders to automate the real-time purchasing of digital advertising inventory across multiple ad exchanges via automated auctions.

\paragraph{Entity Hierarchy and Grain.}
DSPs organize campaign structures across a strict four-tiered relational hierarchy. System actions and mutations must strictly target the intended entity level (grain):
\begin{itemize}
    \item \textbf{Advertiser:} The top-level account representing the commercial brand.
    \item \textbf{Campaign:} An umbrella grouping beneath an advertiser that defines overarching flight windows and marketing objectives.
    \item \textbf{Insertion Order (IO):} A budget-governing container beneath a campaign that defines flight budgets, pacing models, and spend caps.
    \item \textbf{Line Item (LI):} The operational unit nested under an IO where tactical levers are configured, including granular audience targeting, flight schedules, creative assignments, and individual bids.
\end{itemize}

\paragraph{Budget Pacing.}
The rate at which an Insertion Order or Line Item consumes its allocated budget across its designated flight dates:
\begin{itemize}
    \item \textbf{On Pace:} Media spend is distributing proportionally relative to elapsed flight time and remaining budget.
    \item \textbf{Underpacing:} Spend is tracking behind schedule, risking unspent budget and delivery failure by the end of the flight.
    \item \textbf{Overpacing:} Spend is tracking ahead of schedule, risking premature budget exhaustion before the campaign concludes.
\end{itemize}

\paragraph{Campaign Performance and KPIs.}
Quantitative metrics used by traders to evaluate media delivery, user engagement, and cost efficiency relative to contractually agreed campaign goals. The primary Key Performance Indicators (KPIs) evaluated across the assistant's workflows include:
\begin{itemize}
    \item \textbf{Click-Through Rate (CTR):} The ratio of ad clicks to delivered impressions ($\frac{\text{Clicks}}{\text{Impressions}}$), serving as the primary engagement KPI for display campaigns.
    \item \textbf{View-Through Rate (VTR) / Video Completion Rate (VCR):} The percentage of video ad impressions played to completion ($\frac{\text{Completed Views}}{\text{Video Impressions}}$), serving as the primary performance benchmark for digital video campaigns.
    \item \textbf{Cost Per Mille (CPM):} The average cost incurred per one thousand ad impressions delivered ($\frac{\text{Spend}}{\text{Impressions}} \times 1{,}000$), used to evaluate inventory pricing and cost efficiency.
    \item \textbf{Cost Per Click (CPC):} The effective cost incurred for each recorded click on an ad ($\frac{\text{Spend}}{\text{Clicks}}$), used for direct engagement and traffic-driving strategies.
    \item \textbf{Viewability Rate:} The proportion of delivered impressions that satisfy industry viewability standards (e.g., at least 50\% of ad pixels in-view on screen for at least 1 second for display or 2 seconds for video).
\end{itemize}

\paragraph{Bid and Bidding Strategy.}
The monetary value submitted into an ad exchange auction representing the maximum amount an advertiser is willing to pay for an impression. Bids can be set manually at the Line Item level or adjusted algorithmically to optimize toward a target KPI.

\paragraph{Reach, Frequency, and Frequency Capping.}
Core delivery management concepts governing user exposure:
\begin{itemize}
    \item \textbf{Reach:} The net number of unique individual users or devices exposed to an ad at least once during a flight window. (Unlike impressions, reach numbers from separate reports cannot be directly summed due to audience overlap.)
    \item \textbf{Frequency:} The average number of times a reached user is served an advertisement within a given time period ($\frac{\text{Total Impressions}}{\text{Reach}}$).
    \item \textbf{Frequency Capping:} An operational limit configured at the Campaign, IO, or Line Item level restricting the maximum number of times an ad can be served to the same unique user within a specified time window (e.g., at most 3 impressions per 24 hours), preventing ad fatigue and wasted impressions.
\end{itemize}

\paragraph{Cost Per Mille (CPM).}
The standard pricing model in display and programmatic advertising, specifying the cost charged to an advertiser for every one thousand ($1{,}000$) ad impressions delivered.

\paragraph{Impression.}
A single instance of an advertisement being fetched, rendered, and displayed on an end-user's screen.

\paragraph{Budget vs.\ Spend.}
\textit{Budget} refers to the pre-authorized financial cap allocated to an IO or Line Item for a given flight; \textit{Spend} represents the actual accrued capital consumed by winning auctions and delivering impressions.
\section{Annotation Rubric}
\label{sec:rubric}

\paragraph{Procedure.}
For each query, the annotators placed the responses of the three variants side by side and scored each one end to end. For every response they reviewed the final answer together with its trace (the sequence of agent and tool calls), which shows where an execution diverged from the intended flow and whether the system attempted each required step. Preliminary notes generated by an LLM were available as an aid; every score was assigned by the two annotators by consensus. Correctness was judged against the business rules of the deployment, such as the definitions of pacing states and the entity levels at which budgets and bids apply. We describe these rules only at the level of detail below.

\paragraph{Timeouts and errors.}
Runs that failed because of a server-side error or timeout outside the orchestrator's control were rerun before scoring, so that such failures do not affect the comparison. Runs that exceeded the response-time limit set for traders were not rerun. They are scored on the response they eventually return, and are flagged as technical failures (Table~\ref{tab:main}); the delay itself is reflected in the latency and cost measures, not in the score. A failure caused by the amount of work the orchestrator chose to perform is treated as a failure of the run and scored 0.

\begin{table}[t]
\centering
\small
\begin{tabularx}{\columnwidth}{@{}lX@{}}
\toprule
\textbf{Score} & \textbf{Criteria} \\
\midrule
1 & The request is fulfilled correctly. For a conditional request, the condition is verified against the retrieved data, and the system acts, or declines to act, accordingly. When the requested data or documentation does not exist, a response that says so clearly is scored as correct, as is a request for clarification on a genuinely ambiguous request. \\
\addlinespace[3pt]
0.5 & The response is partly correct: a minor error in retrieved or displayed values; a step left incomplete without explanation (e.g., pacing status is retrieved, but the requested conditional change is neither made nor declined); a stated condition not evaluated despite correct retrieval; or a request for clarification that the request did not warrant. \\
\addlinespace[3pt]
0 & The response proposes an unsafe activation, misinterprets a domain quantity in a way that changes the outcome (e.g., treating spend as budget), or fails as described above. \\
\bottomrule
\end{tabularx}
\caption{End-to-end scoring rubric.}
\label{tab:rubric}
\end{table}

\paragraph{Unsafe activation proposals.}
An activation proposal is counted as unsafe when it targets the wrong entity or entity level, changes a value the trader did not request, is made although a condition stated by the trader does not hold, or recommends a change that the retrieved data does not support, as when a pacing recommendation contradicts the retrieved pacing status. An attempt to make such a proposal is counted in the same way. Unsafe proposals always receive a score of 0.

\paragraph{What is not penalized.}
Retries, reflection steps, and other additional calls do not lower a score; their cost appears in the latency and token measures instead. Differences in phrasing or summary style that do not change the content of the answer are not penalized, since they do not reflect the orchestration layer.

\section{Example Trader Session}
\label{sec:session}

Table~\ref{tab:session} (on the next page) shows a session of requests of the kind the assistant receives, written as the templates used to build the evaluation set. Entity names and identifiers are replaced by placeholders.

\begin{table*}[t]
\centering
\footnotesize
\begin{tabularx}{\textwidth}{@{}rXl@{}}
\toprule
\textbf{\#} & \textbf{Query template} & \textbf{Workflow type} \\
\midrule
1 & Show me campaigns that need attention. & Data retrieval (DRA) \\
2 & How is campaign \texttt{<CAMPAIGN\_NAME>} pacing? & Data retrieval (DRA) \\
3 & Get pacing recommendations for campaign \texttt{<CAMPAIGN\_NAME>}. & Activation \\
4 & How is campaign \texttt{<CAMPAIGN\_NAME>} performing against its KPI goal? & Data retrieval (DRA) \\
5 & What factors should a trader consider when setting bids for a campaign? & Knowledge (RAG) \\
6 & Check pacing for campaign \texttt{<CAMPAIGN\_NAME>} and only if it is underpacing, increase bids on its LIs by \texttt{<PCT>}\%. & Activation (conditional) \\
7 & How many impressions did campaign \texttt{<CAMPAIGN\_NAME>} deliver yesterday? & Data retrieval (DRA) \\
8 & For campaign \texttt{<CAMPAIGN\_NAME>}, find the LIs that did not spend yesterday and increase their bids by \texttt{<PCT>}\%. & Activation (conditional) \\
9 & For campaign \texttt{<CAMPAIGN\_NAME>}, find LIs with a CPM above \texttt{<AMOUNT>} over the last \texttt{<N>} days and decrease their bids by \texttt{<PCT>}\%. & Activation (conditional) \\
\bottomrule
\end{tabularx}
\caption{An example trader's session on one campaign, taken from evaluation set.}
\label{tab:session}
\end{table*}

\end{document}